\pdfoutput=1
\documentclass[10pt,twocolumn,letterpaper]{article}
\usepackage[pagenumbers]{cvpr}
\usepackage{tikz}
\usepackage{colortbl}
\usepackage{microtype}
\definecolor{cvprblue}{rgb}{0.21,0.49,0.74}
\usepackage[pagebackref,breaklinks,colorlinks,allcolors=cvprblue]{hyperref}

\newlength{\qualcropwidth}
\newlength{\qualrowsep}

\def\confName{CVPR}
\def\confYear{2027}
\title{Stream-STVSR: Real-Time Streaming \\ Space-Time Video Super-Resolution with Diffusion Models}
\author{
Peilin Sun$^{1,2,3,\dagger}$\hspace{0.75em}%
Guo-Hua Wang$^{3,*}$\hspace{0.75em}%
Xiaohao Chen$^{3}$\hspace{0.75em}%
Qing-Guo Chen$^{3}$\hspace{0.75em}%
Zhao Xu$^{3}$\hspace{0.75em}%
Weihua Luo$^{3}$\\[4pt]
{\normalsize $^{1}$School of Artificial Intelligence, Nanjing University}\\
{\normalsize $^{2}$National Key Laboratory of Novel Software Technology, Nanjing University}\\
{\normalsize $^{3}$Alibaba Group}\\[2pt]
{\small\ttfamily sunpl@lamda.nju.edu.cn \quad wangguohua@alibaba-inc.com}
}

\begin{document}
\twocolumn[{%
\renewcommand\twocolumn[1][]{#1}%
\maketitle
\vspace{-8pt}
\begin{minipage}{\textwidth}
\centering
\begingroup
\noindent\begin{tikzpicture}[x=\textwidth,y=\dimexpr\textwidth*80/100\relax]
  \node[anchor=south west,inner sep=0] at (0,0)
    {\includegraphics[width=0.384\textwidth]{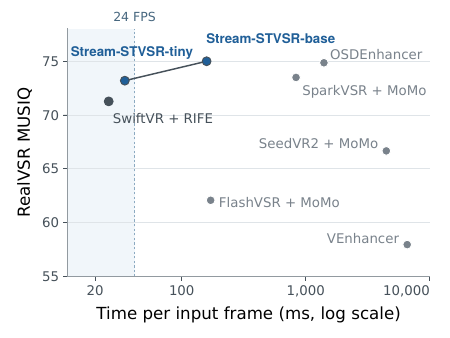}};
  \newcommand{\teaserexample}[4]{%
    \begin{scope}
      \clip (#1,0) rectangle ({#1+0.60},0.36);
      \node[anchor=south west,inner sep=0] at (#1,-0.09)
        {\includegraphics[width=0.60\textwidth]{figures/fig01-teaser/#2-ours-tiny.png}};
      \begin{scope}
        \clip (#1,0)--({#1+#4},0)--({#1+#3},0.36)--(#1,0.36)--cycle;
        \node[anchor=south west,inner sep=0] at (#1,-0.09)
          {\includegraphics[width=0.60\textwidth]{figures/fig01-teaser/#2-lr.png}};
      \end{scope}
      \draw[white,line width=0.8pt] ({#1+#3},0.36)--({#1+#4},0);
      \node[anchor=north west,inner sep=3pt,fill=black,fill opacity=0.45,text opacity=1,text=white,font=\sffamily\fontsize{7}{8}\selectfont] at ({#1+0.009},0.35) {LR};
      \node[anchor=north east,inner sep=3pt,fill=black,fill opacity=0.45,text opacity=1,text=white,font=\sffamily\fontsize{7}{8}\selectfont] at ({#1+0.591},0.35) {Stream-STVSR-tiny};
    \end{scope}
  }
  \teaserexample{0.40}{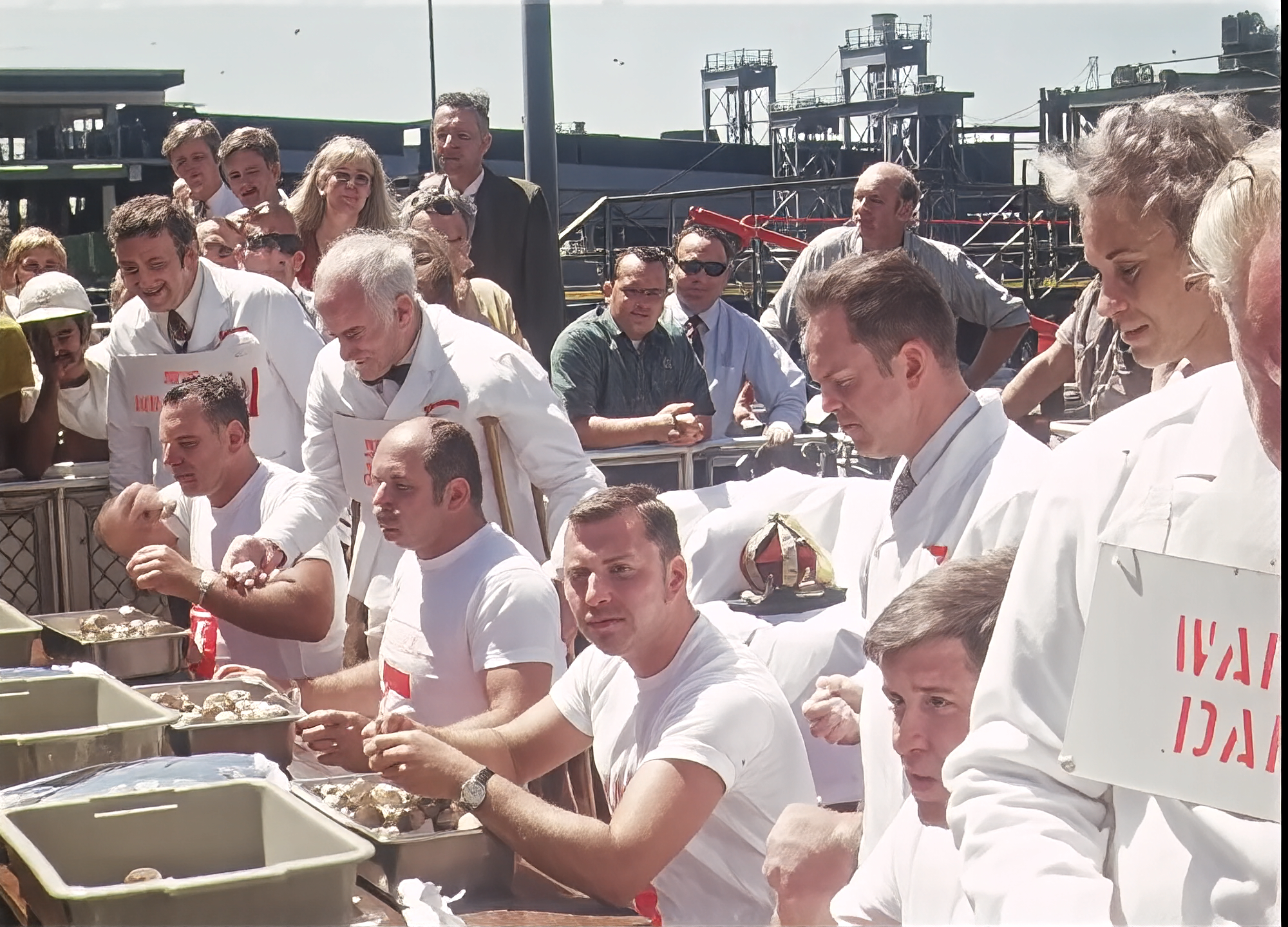}{0.235}{0.365}
  \pgfresetboundingbox
  \path[use as bounding box] (0,0) rectangle (1,0.36);
\end{tikzpicture}\par
\endgroup
\vspace{3pt}
\captionof{figure}{Efficiency and perceptual quality of Stream-STVSR compared with other STVSR methods. Stream-STVSR processes $480\times270$ input videos at 28.75 input FPS, producing $1920\times1080$ output with $4\times$ spatial super-resolution and $2\times$ frame interpolation, enabling real-time processing of 24 FPS inputs.}
\label{fig:teaser}
\end{minipage}
\vspace{6pt}
}]
\begin{NoHyper}
\renewcommand{\thefootnote}{\fnsymbol{footnote}}%
\footnotetext[1]{Corresponding author.}%
\footnotetext[2]{Work done during the internship at Alibaba Cloud Computing.}%
\end{NoHyper}
\begin{abstract}
Space-time video super-resolution (STVSR) aims to increase both the spatial resolution and frame rate of videos. Existing diffusion-based methods achieve strong restoration quality, but their high inference cost limits real-time processing of continuous video streams. To address this limitation, we propose Stream-STVSR, to the best of our knowledge, the first diffusion-based framework for real-time streaming STVSR. Stream-STVSR aggregates temporal context through block-causal modeling, restores the input frames at high resolution in a single step, and uses them to guide intermediate frame generation. To exploit spatial priors from image super-resolution models, we introduce rolling reference memory (RRM) and image prior distillation (IPD). RRM enhances selected input frames with an image super-resolution model and keeps the latest reference available to subsequent chunks even after it leaves the history window. IPD transfers spatial priors from an image super-resolution teacher to the video model, improving detail restoration and perceptual quality. Experiments on both synthetic and real-world benchmarks show that Stream-STVSR achieves competitive perceptual quality while delivering 1080p video at 48 FPS in real time, $40.3\times$ faster than existing diffusion-based STVSR methods such as OSDEnhancer.
Code and models are available at \href{https://github.com/ATH-MaaS/Stream-STVSR}{\texttt{https://github.com/\allowbreak ATH-MaaS/Stream-STVSR}}.
\end{abstract}
\section{Introduction}
\label{sec:intro}

Video capture, bandwidth constraints, and compression often result in limited spatial detail and sparse temporal sampling. Space-time video super-resolution (STVSR) aims to reconstruct videos at higher spatial resolutions and frame rates from these inputs~\cite{Xiang_2020_CVPR,Xu_2021_CVPR,Geng_2022_CVPR,Chen_2022_CVPR,Kim_2025_CVPR}. Applications such as live streaming, video conferencing, and remote interaction require continuous video processing with immediate feedback~\cite{yan2026swiftvr}. These demands motivate the development of STVSR frameworks that can process incoming streams in real time.

Recent diffusion-based STVSR methods~\cite{he2024venhancer,wei2026osdenhancer,chen2026diffst} use a single diffusion model for both spatial restoration and frame interpolation, which remains computationally expensive even with one-step sampling, making real-time processing difficult. We observe that a video diffusion model can recover details in two adjacent input frames using multi-frame context. A two-frame interpolator can then use these restored endpoints to synthesize intermediate frames with the recovered details, enabling high-quality STVSR in real time.

Meanwhile, generative priors have also driven progress in single-image super-resolution, enabling the recovery of realistic textures and fine details~\cite{wang2026strsr,Wu_2024_CVPR,NEURIPS2024_a8223b0a,Duan_2025_ICCV,10.1145/3763346}. However, applying these models independently to each frame often leads to temporal inconsistency and flicker, as frame-wise processing ignores inter-frame dependencies~\cite{yu2026sparkvsrinteractivevideosuperresolution}. Video restoration must preserve both spatial detail and consistency across frames. This suggests an approach to STVSR that draws spatial priors from image super-resolution models and uses video models to capture temporal dependencies.

Building on these observations, we propose \mbox{Stream-STVSR}, a generative framework for \textbf{real-time streaming STVSR}. The framework is based on the video diffusion model and performs spatial restoration in a single step. For each chunk of the input low-resolution video, the video diffusion model uses block-causal attention to combine the current latents with the recent history KV cache and rolling reference memory. Spatial restoration and frame interpolation run in an overlapping pipeline to improve throughput. We introduce a lightweight VAE to reduce encoding and decoding costs.

To use the spatial priors of image super-resolution models, we introduce \textbf{rolling reference memory (RRM)} and \textbf{image prior distillation (IPD)}. RRM enhances selected input frames with an image super-resolution model and retains the latest enhanced frame as a reference for subsequent chunks even after it leaves the history window. IPD transfers spatial priors from an image super-resolution teacher to the video model through distribution matching on randomly sampled output frames. We combine this supervision with video reconstruction and temporal constraints to improve detail restoration and perceptual quality.

Experiments show that Stream-STVSR achieves high-quality, real-time space-time video super-resolution on both synthetically degraded and real-world videos. Among the real-time methods, Stream-STVSR achieves the best results on most perceptual quality metrics across multiple datasets. As shown in Fig.~\ref{fig:teaser}, Stream-STVSR performs $4\times$ spatial super-resolution and $2\times$ frame interpolation in real time, converting low-resolution inputs into high-frame-rate 1080p video while restoring fine textures and structural details.

Our main contributions are as follows:
\begin{itemize}
    \item We propose Stream-STVSR, which, to our knowledge, is the first diffusion-based framework for real-time streaming STVSR. Stream-STVSR uses multi-frame context to restore spatial detail in a single step, then interpolates between adjacent restored frames to increase both spatial resolution and frame rate in real time.
    \item We introduce rolling reference memory and image prior distillation, using image super-resolution priors to improve detail restoration and perceptual quality.
    \item Extensive experiments demonstrate that Stream-STVSR achieves competitive restoration quality in real-time streaming STVSR. Stream-STVSR advances the Pareto frontier for the trade-off between speed and quality.
\end{itemize}
\section{Related Work}
\label{sec:related_work}

\subsection{Video Super-Resolution}
Video super-resolution (VSR) exploits complementary information across video frames to recover high-resolution details. Early methods leverage temporal redundancy through inter-frame alignment, recurrent propagation, and temporal feature aggregation~\cite{tian2020tdan,chan2021basicvsr,Chan_2022_CVPR,Isobe_2020_CVPR}. Transformer-based methods further improve spatiotemporal modeling~\cite{DBLP:journals/tip/LiangCFZRLTG24,DBLP:conf/nips/LiangFXRIGC0TG22}. Nevertheless, reconstruction-oriented methods often produce overly smooth results in severely degraded regions, limiting texture realism. Recent diffusion-based methods leverage generative priors to recover richer textures, while incorporating conditioning and temporal modeling to maintain fidelity and cross-frame consistency~\cite{Zhou_2024_CVPR,Chen_2024_CVPR,rota2024enhancing,Xie_2025_ICCV,Wang_2025_CVPR,ICLR2026_876b4536,DBLP:conf/eccv/YangHMZ24}. To reduce the cost of iterative sampling, recent approaches achieve one-step video restoration through distillation~\cite{Zhuang_2026_CVPR,yan2026swiftvr,Lv_2026_CVPR,pmlr-v306-zhang26dm}, fine-tuning pretrained video diffusion models~\cite{chen2025dove,yu2026sparkvsrinteractivevideosuperresolution}, and adversarial post-training~\cite{wang2025seedvr2}. These methods primarily focus on spatial restoration of existing frames, whereas our work addresses joint spatiotemporal restoration, enhancing spatial details while reconstructing missing intermediate frames.

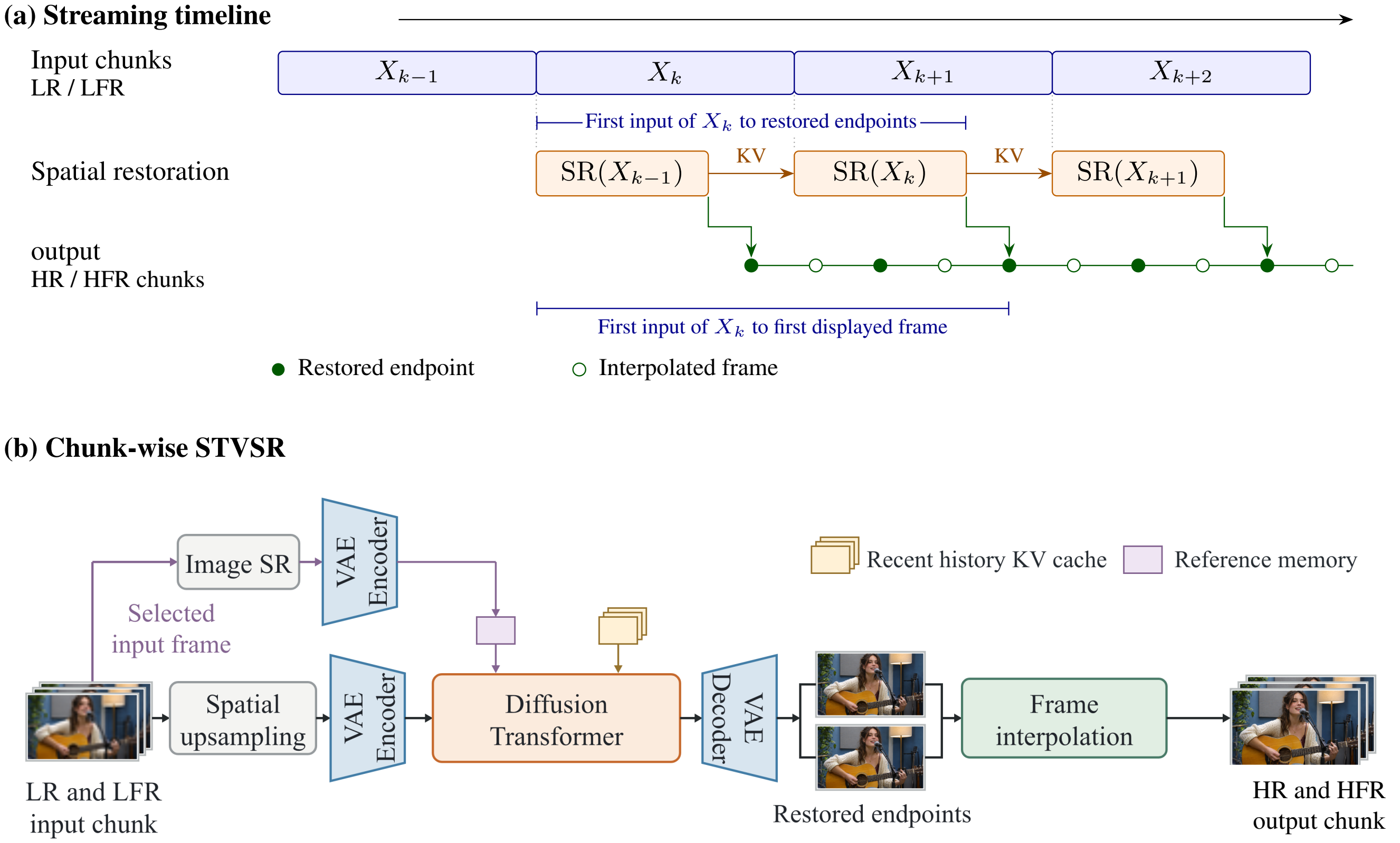
\begin{figure*}[t]
    \centering
    \newcommand{\panelheading}[1]{{\normalsize\bfseries #1}}
    \begin{tikzpicture}
      \node[anchor=south west,inner sep=0,outer sep=0] (timeline) at (0,0)
        {\includegraphics[width=\textwidth,trim=0 3mm 0 0,clip]{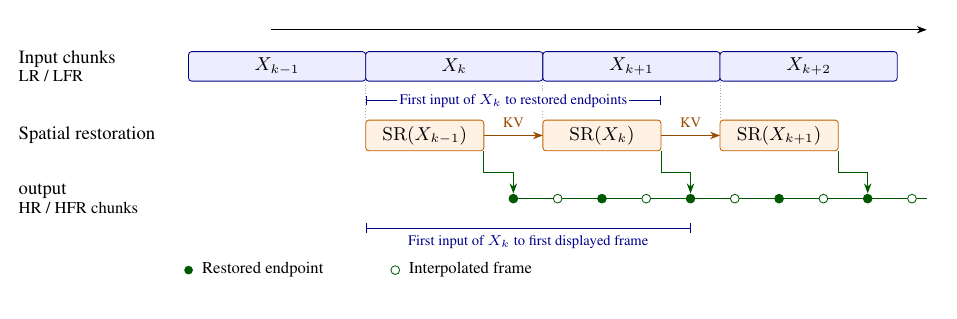}};
      \node[anchor=base west,inner sep=0,outer sep=0] at ([yshift=-17bp]timeline.north west)
        {\panelheading{(a) Streaming timeline}};
    \end{tikzpicture}\par
    \smallskip
    {\microtypesetup{protrusion=false}\raggedright\noindent\panelheading{(b) Chunk-wise STVSR}\par}
    \begin{tikzpicture}
      \node[anchor=south west,inner sep=0] (diagram) at (0,0)
        {\includegraphics[width=\textwidth]{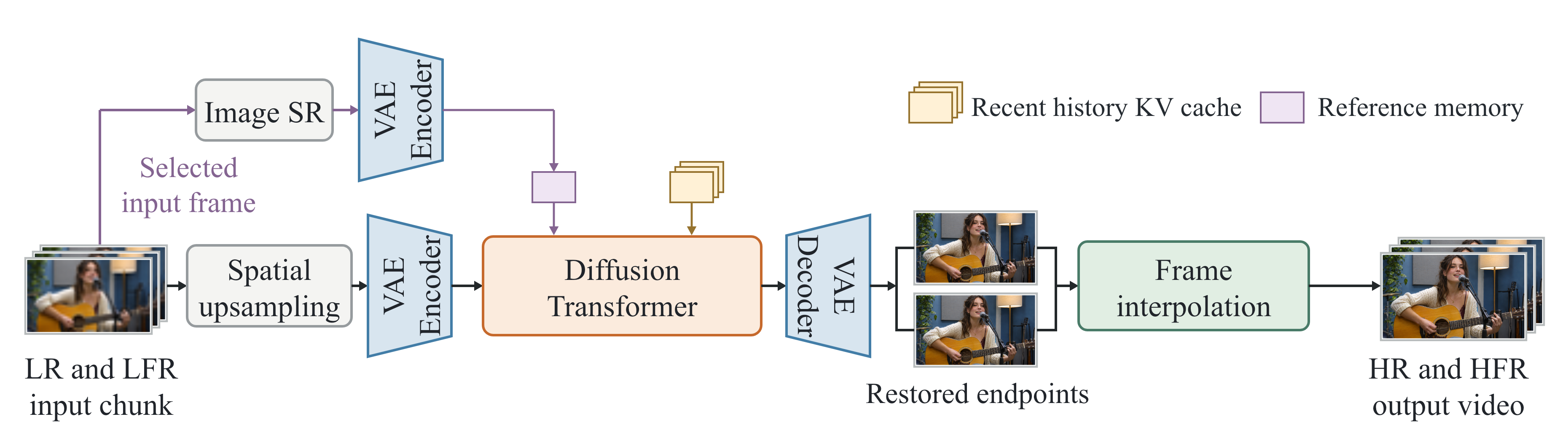}};
      \begin{scope}[x={(diagram.south east)},y={(diagram.north west)}]
        \fill[white] (.86,0) rectangle (1,.213);
        \node[align=center,inner sep=0,font=\small] at (.944,.102)
          {HR and HFR\\output chunk};
      \end{scope}
    \end{tikzpicture}
    \caption{\textbf{Streaming inference.} (a) As input chunks arrive, Stream-STVSR restores the preceding chunk while earlier frames play back. (b) For each low-resolution, low-frame-rate chunk $X_k$, the DiT uses the recent history KV cache and rolling reference memory to restore the current chunk's high-resolution latents in a single step. The interpolator takes adjacent high-resolution frames from the decoder as endpoints and uses the details recovered from multi-frame context to synthesize intermediate frames at the target frame rate.}
    \label{fig:online_inference}
\end{figure*}

\subsection{Video Frame Interpolation}
Video frame interpolation (VFI) aims to reconstruct intermediate frames from input keyframes to increase temporal resolution. Conventional methods establish inter-frame correspondences through optical flow estimation~\cite{huang2022rife,Kong_2022_CVPR} or adaptive kernel prediction~\cite{Niklaus_2017_ICCV,Lee_2020_CVPR} to guide frame synthesis. While iterative denoising limits the real-time applicability of multi-step methods~\cite{danier2024ldmvfi,Peng_2026_CVPR}, one-step diffusion approaches reduce sampling costs~\cite{pmlr-v306-ding26t,zhang2026speed}. Moreover, many methods interpolate between only two keyframes, making limited use of longer-range temporal information. Existing VFI methods primarily focus on temporal reconstruction, whereas our work addresses streaming STVSR, combining spatial detail restoration, frame rate enhancement, and real-time processing.

\subsection{Space-Time Video Super-Resolution}
STVSR aims to increase both spatial resolution and frame rate. Early learning-based methods jointly model spatial and temporal information to perform both tasks in a unified framework~\cite{STAR2020,Xiang_2020_CVPR,Xu_2021_CVPR,Geng_2022_CVPR}. Zooming Slow-Mo~\cite{Xiang_2020_CVPR} combines feature interpolation with a deformable ConvLSTM to align and aggregate temporal information. TMNet~\cite{Xu_2021_CVPR} further introduces temporal modulation for controllable feature interpolation, enabling frame reconstruction at arbitrary intermediate timestamps. Recent diffusion-based methods use generative priors to improve texture reconstruction and perceptual quality~\cite{he2024venhancer}, while one-step approaches seek to reduce inference costs~\cite{wei2026osdenhancer,chen2026diffst}. VEnhancer~\cite{he2024venhancer} adapts a pretrained video diffusion model with a trainable video ControlNet to jointly increase spatial resolution and frame rate. To reduce sampling costs, OSDEnhancer~\cite{wei2026osdenhancer} uses one-step diffusion with separate LoRA modules for temporal coherence and texture recovery. DiffST~\cite{chen2026diffst} combines one-step video diffusion with cross-frame context aggregation and video representation guidance for joint spatiotemporal reconstruction. Although one-step methods reduce inference costs, real-time STVSR for continuously arriving video remains challenging and is the focus of our work.
\section{Method}
\label{sec:method}

\subsection{Overall Framework}
\label{sec:overall_framework}

We propose Stream-STVSR, a generative framework for real-time streaming STVSR. Built on a pretrained video diffusion model, Stream-STVSR restores spatial details in a single step and increases the frame rate through frame interpolation. Under complex degradations, two adjacent frames may both be blurred, while other accessible frames still contain clear structures and details. We therefore first aggregate temporal information from the current chunk and a bounded history through video spatial restoration, incorporating reference cues to improve the interpolation endpoints. A frame interpolation module then synthesizes intermediate frames between adjacent restored frames. This design allows temporal reconstruction to benefit from multi-frame context through the restored endpoints while retaining the low computational cost of two-frame interpolation.

As illustrated in Fig.~\ref{fig:online_inference}, Stream-STVSR processes incoming video chunk by chunk, using block-causal attention to restore each chunk with context from the recent history KV cache and rolling reference memory. We use a lightweight autoencoder to reduce encoding and decoding costs, and organize spatial restoration and frame interpolation into a pipeline with overlapping execution to improve streaming throughput.

Specifically, for the $k$-th low-resolution input chunk $X_k$, we first upsample it to the target spatial resolution and encode it into a latent representation $z_k^{\mathrm{LQ}}$ using a lightweight encoder. Conditioned on the historical context and reference information, the Diffusion Transformer (DiT) $v_\theta$ produces the high-quality latent through a single update:
\begin{equation}
    \hat z_k^{\mathrm{HQ}}
    = z_k^{\mathrm{LQ}}
    - \sigma_t v_\theta\left(z_k^{\mathrm{LQ}}, t; \mathcal H_k, \mathcal R_k\right),
    \label{eq:one_step_restoration}
\end{equation}
where $t$ is the fixed restoration timestep, $\sigma_t$ is the corresponding single-step update coefficient, and $\mathcal H_k$ and $\mathcal R_k$ denote a KV cache of recent chunks and rolling reference memory, respectively. Starting from the input latent that preserves the video structure, the model performs spatial restoration with a single network evaluation. The restored latent is decoded into high-resolution frames using a lightweight decoder. The interpolator then uses adjacent restored frames to guide intermediate frame generation, allowing temporal reconstruction to benefit from the temporal context and details recovered during spatial restoration. This produces a high-resolution, high-frame-rate video.

We draw on spatial priors from image super-resolution models through rolling reference memory (RRM) and image prior distillation (IPD). During block-causal inference, RRM provides each chunk with the latest reference I-frame enhanced by the image super-resolution model. During training, IPD transfers spatial priors from an image super-resolution teacher through distribution matching on sampled output frames to improve detail recovery and perceptual quality.

We describe rolling reference memory and image prior distillation in detail below.

\subsection{Rolling Reference Memory}
\label{sec:rolling_reference_memory}

A bounded history limits computation and memory use during streaming restoration, but discards reference frames as the window advances. Subsequent chunks can therefore lose access to high-quality detail cues. We introduce rolling reference memory to retain reference information separately from the recent history, so that it remains available after leaving the history window.

Since codec I-frames often occur at scene changes, we use them as references and selectively enhance them to provide subsequent chunks with details of the new scene at a low inference cost. When a selected reference frame arrives, we enhance it and encode it once with the lightweight encoder. During chunk-wise restoration, the model accesses the current chunk, recent history, and reference memory. The recent history provides local temporal context, while the reference memory supplies structural and appearance cues to guide detail reconstruction.

Each subsequent chunk reads the same reference latent, even after the selected reference frame leaves the recent history window. We update the reference memory when a new reference frame arrives.

\begin{figure*}[t]
    \centering
    \includegraphics[width=\textwidth]{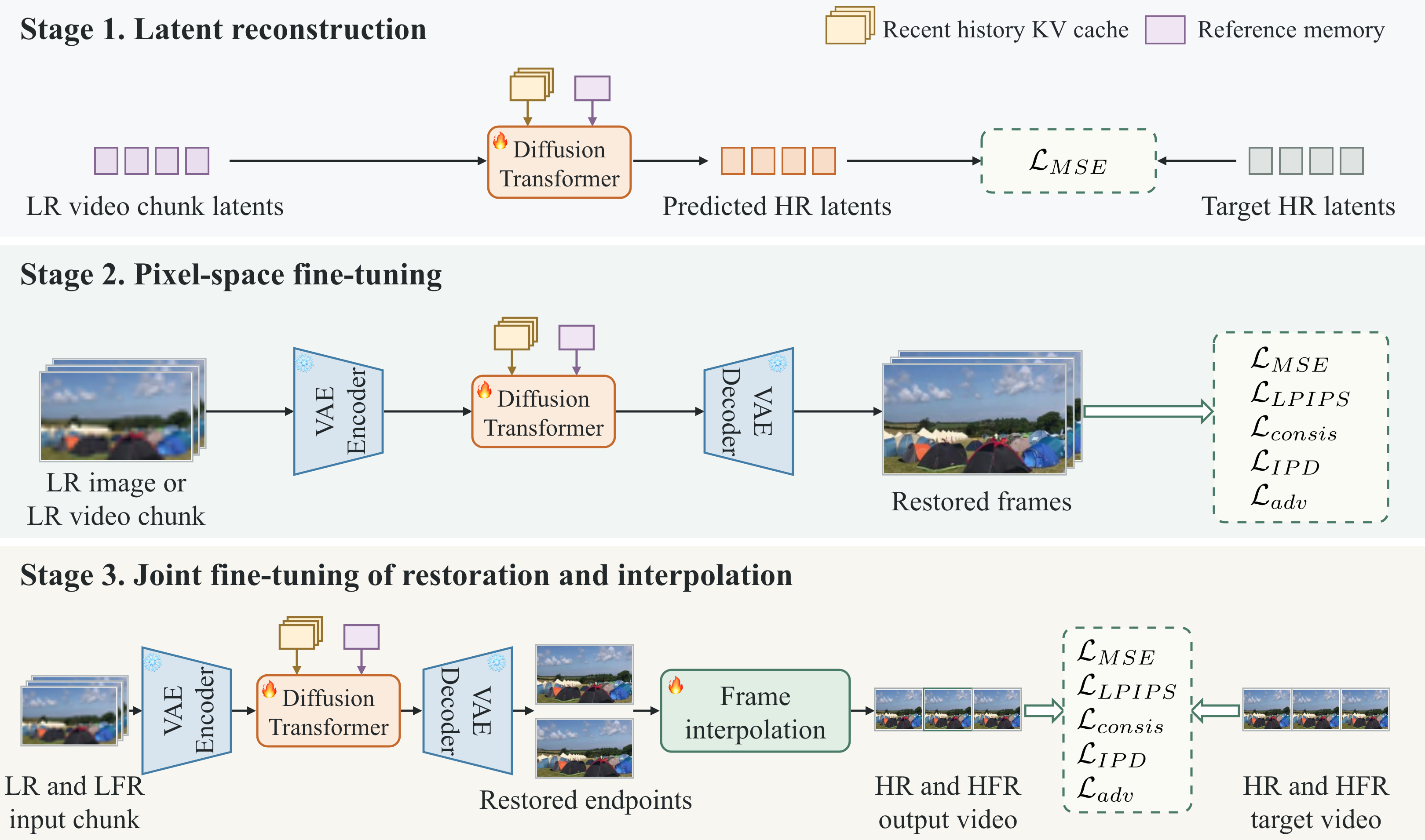}
    \caption{\textbf{Three-stage training of Stream-STVSR.} The DiT first learns to reconstruct high-resolution latents, then refines decoded frames under pixel-space supervision. Finally, we jointly fine-tune the DiT and the interpolator on the full output sequence. In all three stages, the DiT uses the recent history KV cache and rolling reference memory.}
    \label{fig:training_pipeline}
\end{figure*}

\subsection{Image Prior Distillation}
\label{sec:image_prior_distillation}

We introduce image prior distillation to improve spatial restoration with priors from an image super-resolution model. During training, we combine frame-level distribution supervision from the image teacher with video reconstruction and temporal constraints to improve detail restoration and perceptual quality.

Given a low-resolution input video $X$ and its restored output $\hat Y$, we randomly sample a frame index $j$ to obtain the corresponding input frame $x_j$ and restored frame $\hat y_j$. For a low-resolution frame $x$, let $q_\theta(y\mid x)$ denote the conditional distribution of frames restored by the video model, and $p_T(y\mid x)$ the conditional distribution modeled by the image super-resolution teacher. We define the frame-level distribution matching objective as
\begin{equation}
\mathcal J_{\mathrm{IPD}}(\theta)
=\mathbb E_x\!\left[D_{\mathrm{KL}}\!\left(q_\theta(\cdot\mid x)\,\|\,p_T(\cdot\mid x)\right)\right].
\end{equation}

We optimize this objective through distribution matching distillation~\cite{Yin_2024_CVPR}. We first encode the restored frame $\hat y_j$ into a latent representation $u_j$ using the teacher's image encoder $E_{\mathrm{img}}$. We then sample a timestep $\tau$ and add noise according to the teacher's noise schedule:
\begin{equation}
\begin{aligned}
u_j &= E_{\mathrm{img}}(\hat y_j),\\
u_{j,\tau} &= \alpha_\tau u_j+\sigma_\tau\epsilon,
\qquad \epsilon\sim\mathcal N(0,I).
\end{aligned}
\end{equation}

Given the same noisy latent $u_{j,\tau}$, timestep $\tau$, and input frame $x_j$, the frozen teacher and a trainable auxiliary branch estimate the scores of the target and current generated distributions at this noise level, denoted by $s_T(u_{j,\tau},\tau;x_j)$ and $s_F(u_{j,\tau},\tau;x_j)$, respectively. To train the auxiliary branch, we detach $u_j$ and optimize its denoising objective on the noisy samples, allowing it to track the video model's evolving output distribution.

When updating the video model, we freeze both the teacher and the auxiliary branch and estimate the distillation gradient from their score difference:
\begin{equation}
\begin{aligned}
\nabla_\theta\mathcal L_{\mathrm{IPD}}
&\approx \mathbb E_{X,j,\tau,\epsilon}
\!\Bigg[w(\tau)\left(\frac{\partial u_{j,\tau}}{\partial\theta}\right)^{\!\top}\\
&\quad{}\cdot\left(s_F(u_{j,\tau},\tau;x_j)-s_T(u_{j,\tau},\tau;x_j)\right)\Bigg],
\end{aligned}
\end{equation}
where $w(\tau)$ is a timestep-dependent weight. During backpropagation, we treat the score difference as a fixed gradient signal. This signal passes through the image encoder to the sampled restored frame, then through the lightweight decoder to the DiT.

\subsection{Training Pipeline}
\label{sec:training_pipeline}

In Stream-STVSR, each restored frame at an observed timestamp serves both as a super-resolution output and as an endpoint for interpolation. We therefore train Stream-STVSR in three stages, as illustrated in Fig.~\ref{fig:training_pipeline}. We first learn to restore the observed frames using video context, then refine their textures and temporal consistency. Finally, we jointly train the DiT and the interpolator so that supervision at intermediate timestamps also guides endpoint restoration.

\noindent\textbf{Stage 1: Latent Reconstruction.}
We first train the DiT $v_\theta$ to restore each chunk in a single step. Given the low-resolution latents of the current chunk, the DiT uses the recent history KV cache and the reference latent to predict the corresponding high-resolution latents. We minimize the mean squared error (MSE) between the predicted latent $\hat z_k^{\mathrm{HQ}}$ and the ground-truth latent $z_k^{\mathrm{HQ}}$:
\begin{equation}
\mathcal L_{\mathrm{latent}}
= \frac{1}{N_z}\bigl\|\hat z_k^{\mathrm{HQ}}-z_k^{\mathrm{HQ}}\bigr\|_2^2,
\end{equation}
where $N_z$ is the number of elements in $z_k^{\mathrm{HQ}}$. Computing the loss directly in latent space improves training efficiency by avoiding the cost of decoding each prediction. During training, we randomly drop the reference condition so that the DiT also learns to restore frames from video context alone.

\noindent\textbf{Stage 2: Pixel-Space Fine-Tuning.}
Even when the predicted latents are close to the target, decoded textures can appear blurred or flicker across frames. We therefore fine-tune the DiT in pixel space using both images and videos. Let $\hat y_i$ and $y_i$ denote the restored and ground-truth frames, respectively. For a sample of $T$ frames, we average the pixel MSE and perceptual distance over frames:
\begin{equation}
\begin{aligned}
\mathcal L_{\mathrm{MSE}} &= \frac{1}{TN}\sum_{i=1}^{T}\|\hat y_i-y_i\|_2^2,\\
\mathcal L_{\mathrm{LPIPS}} &= \frac{1}{T}\sum_{i=1}^{T}\operatorname{LPIPS}(\hat y_i,y_i),
\end{aligned}
\end{equation}
where $N$ is the number of elements in $y_i$. For videos, we compute the mean absolute error between the frame-to-frame changes in the restored and ground-truth sequences:
\begin{equation}
\mathcal L_{\mathrm{consis}} =
\frac{1}{(T-1)N}\sum_{i=1}^{T-1}
\bigl\|(\hat y_{i+1}-\hat y_i)-(y_{i+1}-y_i)\bigr\|_1.
\end{equation}
This term encourages recovered details to follow scene motion and reduces flicker.

Several plausible fine textures may explain the same low-resolution observation. We therefore apply the IPD objective defined in Sec.~\ref{sec:image_prior_distillation} to a randomly sampled restored frame, with the teacher conditioned on the corresponding low-resolution frame. To reduce grid-like artifacts in the restored frames, we use a conditional PatchGAN discriminator~\cite{bohan2023seraena} for local adversarial supervision. The Stage~2 objective for the DiT is
\begin{equation}
\mathcal{L}_{2}
= \mathcal{L}_{\mathrm{MSE}} + \mathcal{L}_{\mathrm{LPIPS}}
 + \mathcal{L}_{\mathrm{consis}} + \mathcal{L}_{\mathrm{IPD}}
 + \lambda_{\mathrm{adv}}\mathcal{L}_{\mathrm{adv}},
\label{eq:stage2_objective}
\end{equation}
where the first four terms have unit weight and $\lambda_{\mathrm{adv}}$ weights the adversarial loss. We keep the encoder and decoder frozen and propagate the combined gradient through the decoder to update the DiT.

\noindent\textbf{Stage 3: Joint Fine-Tuning of Restoration and Interpolation.}
Stage~2 supervises only spatial super-resolution, whereas STVSR requires both spatial restoration and frame interpolation. To improve overall STVSR performance, we jointly fine-tune the DiT and the pretrained interpolator using the Stage~2 objective in Eq.~\eqref{eq:stage2_objective} on the full sequence of restored and interpolated frames. Supervision on intermediate frames helps the interpolator adapt to the restored endpoints and guides the DiT to recover details that improve interpolation.

\subsection{Streaming Inference}
\label{sec:streaming_inference}

As illustrated in Fig.~\ref{fig:online_inference}, Stream-STVSR uses a causal chunk-wise inference protocol. Once all frames in chunk $X_k$ have arrived, we spatially upsample them and pass them to the encoder, which carries its temporal state across chunks. The DiT restores the current chunk's high-resolution latents in a single step using the KV cache and the latest reference latent. After processing each chunk, we append its KV states to the cache and evict entries outside the history window. Reference updates are independent of this window. We select a reference frame from the I-frames identified by the video codec, enhance it with the image super-resolution model, and encode it. Subsequent chunks reuse the resulting latent until a new reference latent is ready. The decoder carries its temporal state across chunks and converts the restored latents into high-resolution frames.

As soon as two adjacent restored frames are available, the interpolator synthesizes intermediate frames at the target frame rate. At each chunk boundary, we retain the last restored frame of the previous chunk and use it with the first restored frame of the next chunk to interpolate across the boundary. While the interpolator processes available frame pairs, the spatial restoration module can process the next chunk.

\section{Experiments}
\label{sec:experiments}

\subsection{Experimental Settings}
\label{sec:experimental_settings}

\begin{table*}[t]
\centering
\caption{Quantitative results. The best and second-best results are \textbf{bolded} and \underline{underlined}, respectively; \textcolor{red}{red} marks the best results among real-time methods. Ours-Base and Ours-Tiny use the Wan VAE and Tiny VAE, respectively.}
\label{tab:main_comparison}
\definecolor{ourscolumn}{RGB}{232,244,252}
\setlength{\tabcolsep}{3.5pt}
\setlength{\aboverulesep}{0pt}
\setlength{\belowrulesep}{0pt}
\setlength{\cmidrulesep}{0pt}
\setlength{\extrarowheight}{0.7pt}
\renewcommand{\arraystretch}{1.12}
\newcommand{\stmethodheader}[1]{%
\raisebox{\dimexpr-\dp\csname @arstrutbox\endcsname-.5\aboverulesep-.5\belowrulesep-.5\cmidrulewidth-.5\height+.5\depth\relax}[0pt][0pt]{#1}%
}
\resizebox{\textwidth}{!}{%
\begin{tabular}{lccccccccc>{\columncolor{ourscolumn}}c|c>{\columncolor{ourscolumn}}c}
\toprule
 & & \multicolumn{9}{c}{\textbf{Non-real-time}} & \multicolumn{2}{c}{\textbf{Real-time}} \\
\cmidrule(lr){3-11}\cmidrule(lr){12-13}
Dataset & Metric & \multicolumn{3}{c}{MoMo} & \multicolumn{3}{c}{SPEED} & \multicolumn{1}{c}{\stmethodheader{VEnhancer}} & \multicolumn{1}{c}{\stmethodheader{OSDEnhancer}} & \multicolumn{1}{>{\columncolor{ourscolumn}}c|}{} & \multicolumn{1}{c}{\stmethodheader{\shortstack{\textbf{SwiftVR}\\\textbf{+ RIFE}}}} & \multicolumn{1}{>{\columncolor{ourscolumn}}c}{} \\
\cmidrule(lr){3-5}\cmidrule(lr){6-8}
 & & \multicolumn{1}{c}{SeedVR2} & \multicolumn{1}{c}{FlashVSR} & \multicolumn{1}{c}{SparkVSR} & \multicolumn{1}{c}{SeedVR2} & \multicolumn{1}{c}{FlashVSR} & \multicolumn{1}{c}{SparkVSR} & & & \multicolumn{1}{>{\columncolor{ourscolumn}}c|}{\raisebox{6pt}[0pt][0pt]{\textbf{Ours-Base}}} & & \multicolumn{1}{>{\columncolor{ourscolumn}}c}{\raisebox{6pt}[0pt][0pt]{\textbf{Ours-Tiny}}} \\
\midrule
\multicolumn{2}{c}{Runtime (s) $\downarrow$} & 3215 & 123.4 & 602.6 & 3406 & 91.61 & 601.3 & 4731 & 1012 & 114.5 & 18.59 & 25.07 \\
\multicolumn{2}{c}{Input FPS $\uparrow$} & 0.2240 & 5.841 & 1.197 & 0.2120 & 7.870 & 1.199 & 0.1520 & 0.7130 & 6.296 & 38.79 & 28.75 \\
\midrule
\raisebox{\dimexpr-3.5\ht\csname @arstrutbox\endcsname-3.5\dp\csname @arstrutbox\endcsname\relax}[0pt][0pt]{UDM10} & PSNR $\uparrow$ & 23.09 & 23.50 & 23.24 & 23.19 & 23.59 & 23.50 & 20.34 & \textbf{25.97} & 22.85 & \textcolor{red}{\underline{23.90}} & 22.74 \\
 & SSIM $\uparrow$ & 0.6688 & 0.6806 & 0.6673 & 0.6760 & 0.6873 & 0.6848 & 0.6662 & \textbf{0.7634} & 0.6691 & \textcolor{red}{\underline{0.7088}} & 0.6671 \\
 & LPIPS $\downarrow$ & 0.3921 & 0.3113 & 0.3807 & 0.3793 & \underline{0.3078} & 0.3622 & 0.4504 & \textbf{0.2617} & 0.3261 & 0.3470 & \textcolor{red}{0.3318} \\
 & DISTS $\downarrow$ & 0.2205 & 0.1763 & 0.2105 & 0.2138 & \underline{0.1712} & 0.1907 & 0.2490 & \textbf{0.1240} & 0.1743 & 0.1902 & \textcolor{red}{0.1850} \\
 & MUSIQ $\uparrow$ & 39.70 & 56.63 & 62.15 & 39.00 & 54.61 & 59.67 & 40.85 & \textbf{66.10} & \underline{65.78} & 56.79 & \textcolor{red}{65.61} \\
 & NIQE $\downarrow$ & 4.336 & \underline{4.116} & 4.857 & 4.822 & 4.593 & 4.902 & 6.131 & 4.519 & 4.227 & 4.530 & \textcolor{red}{\textbf{3.557}} \\
 & CLIPIQA $\uparrow$ & 0.3380 & 0.4844 & \textbf{0.5924} & 0.3136 & 0.4728 & 0.5523 & 0.3173 & 0.5465 & 0.5650 & 0.4223 & \textcolor{red}{\underline{0.5882}} \\
 & DOVER $\uparrow$ & 0.3481 & 0.4805 & 0.6029 & 0.3512 & 0.4787 & 0.6062 & 0.4036 & 0.5601 & \underline{0.6319} & 0.4535 & \textcolor{red}{\textbf{0.6590}} \\
\midrule
\raisebox{\dimexpr-3.5\ht\csname @arstrutbox\endcsname-3.5\dp\csname @arstrutbox\endcsname\relax}[0pt][0pt]{YouHQ40} & PSNR $\uparrow$ & 21.18 & 21.84 & 21.38 & 21.38 & 21.96 & 21.67 & 19.65 & \textbf{23.85} & 21.24 & \textcolor{red}{\underline{22.48}} & 21.28 \\
 & SSIM $\uparrow$ & 0.5835 & 0.5914 & 0.5702 & 0.5897 & 0.5987 & 0.5885 & 0.5893 & \textbf{0.6674} & 0.5682 & \textcolor{red}{\underline{0.6186}} & 0.5659 \\
 & LPIPS $\downarrow$ & 0.3578 & 0.3150 & 0.3796 & 0.3505 & \underline{0.3138} & 0.3643 & 0.5003 & \textbf{0.2978} & 0.3199 & 0.3261 & \textcolor{red}{0.3252} \\
 & DISTS $\downarrow$ & 0.1614 & 0.1493 & 0.1871 & 0.1549 & \underline{0.1436} & 0.1672 & 0.2412 & \textbf{0.1278} & 0.1597 & \textcolor{red}{0.1443} & 0.1622 \\
 & MUSIQ $\uparrow$ & 60.26 & 61.44 & 64.99 & 58.49 & 59.46 & 62.81 & 36.10 & 65.90 & \underline{69.17} & 62.00 & \textcolor{red}{\textbf{69.83}} \\
 & NIQE $\downarrow$ & \textbf{3.271} & 3.652 & 4.293 & 3.789 & 4.199 & 4.306 & 7.006 & 4.154 & 3.841 & 3.627 & \textcolor{red}{\underline{3.328}} \\
 & CLIPIQA $\uparrow$ & 0.4767 & 0.5001 & \textbf{0.6016} & 0.4509 & 0.5012 & 0.5699 & 0.3354 & 0.5277 & 0.5864 & 0.5027 & \textcolor{red}{\underline{0.5906}} \\
 & DOVER $\uparrow$ & 0.6567 & 0.6884 & 0.7009 & 0.6510 & 0.6830 & 0.7049 & 0.5388 & 0.6890 & \textbf{0.7249} & 0.6633 & \textcolor{red}{\underline{0.7187}} \\
\midrule
\raisebox{\dimexpr-3.5\ht\csname @arstrutbox\endcsname-3.5\dp\csname @arstrutbox\endcsname\relax}[0pt][0pt]{RealVSR} & PSNR $\uparrow$ & 18.21 & 18.88 & 17.93 & 18.48 & \underline{19.03} & 18.30 & 17.16 & \textbf{19.81} & 17.82 & \textcolor{red}{18.57} & 17.67 \\
 & SSIM $\uparrow$ & 0.5382 & 0.5050 & 0.5184 & \underline{0.5453} & 0.5120 & 0.5323 & 0.4566 & \textbf{0.5948} & 0.5020 & \textcolor{red}{0.5132} & 0.4751 \\
 & LPIPS $\downarrow$ & 0.2624 & 0.2724 & 0.2482 & 0.2639 & 0.2777 & 0.2467 & 0.4365 & \textbf{0.2011} & \underline{0.2320} & 0.2646 & \textcolor{red}{0.2481} \\
 & DISTS $\downarrow$ & 0.1471 & 0.1460 & 0.1440 & 0.1431 & 0.1441 & 0.1381 & 0.2170 & \textbf{0.1088} & \underline{0.1311} & 0.1506 & \textcolor{red}{0.1474} \\
 & MUSIQ $\uparrow$ & 66.67 & 62.09 & 73.48 & 64.25 & 59.57 & 71.92 & 57.98 & \underline{74.84} & \textbf{74.98} & 71.26 & \textcolor{red}{73.18} \\
 & NIQE $\downarrow$ & \underline{3.726} & 3.731 & 4.014 & 4.097 & 4.293 & 4.599 & 4.457 & 5.436 & 4.200 & 3.896 & \textcolor{red}{\textbf{3.519}} \\
 & CLIPIQA $\uparrow$ & 0.4293 & 0.3918 & \textbf{0.5984} & 0.3925 & 0.3876 & 0.5302 & 0.3420 & 0.5627 & \underline{0.5776} & 0.4382 & \textcolor{red}{0.5006} \\
 & DOVER $\uparrow$ & 0.5303 & 0.5071 & \underline{0.6256} & 0.5243 & 0.4983 & 0.6164 & 0.4821 & \textbf{0.6444} & 0.6141 & 0.5580 & \textcolor{red}{0.5756} \\
\midrule
\raisebox{\dimexpr-1.5\ht\csname @arstrutbox\endcsname-1.5\dp\csname @arstrutbox\endcsname\relax}[0pt][0pt]{VideoLQ} & MUSIQ $\uparrow$ & 39.59 & 43.52 & 40.11 & 38.51 & 41.84 & 38.92 & 30.44 & \textbf{53.23} & \underline{48.59} & 48.19 & \textcolor{red}{48.56} \\
 & NIQE $\downarrow$ & 4.892 & 4.344 & 5.273 & 5.105 & 4.739 & 5.223 & 6.920 & 4.477 & \underline{4.073} & 4.270 & \textcolor{red}{\textbf{4.004}} \\
 & CLIPIQA $\uparrow$ & 0.2543 & 0.3422 & 0.3316 & 0.2289 & 0.3115 & 0.2916 & 0.2819 & \textbf{0.4567} & 0.3918 & 0.3164 & \textcolor{red}{\underline{0.3954}} \\
 & DOVER $\uparrow$ & 0.4682 & 0.5134 & 0.5142 & 0.4620 & 0.5099 & 0.5123 & 0.4016 & \textbf{0.5510} & 0.5286 & 0.4769 & \textcolor{red}{\underline{0.5353}} \\
\bottomrule
\end{tabular}%
}
\end{table*}

\noindent\textbf{Datasets.}
We evaluate Stream-STVSR on UDM10~\cite{PFNL}, YouHQ40~\cite{Zhou_2024_CVPR}, RealVSR~\cite{Yang_2021_ICCV}, and VideoLQ~\cite{chan2022investigating}. For restoration quality, we evaluate $4\times$ spatial super-resolution with $4\times$ frame interpolation. We measure end-to-end runtime on 2 GPUs with $480\times270$ input, $1920\times1080$ output, and $2\times$ frame interpolation. We compute input FPS by dividing the number of input frames by the end-to-end runtime in seconds. UDM10, YouHQ40, and RealVSR provide corresponding high-quality reference videos for full-reference evaluation, while VideoLQ is evaluated using no-reference metrics.

\noindent\textbf{Evaluation Metrics.}
We assess restored videos in terms of reconstruction fidelity and perceptual quality. PSNR and SSIM~\cite{1284395} measure reconstruction fidelity. For perceptual quality, LPIPS~\cite{Zhang_2018_CVPR} and DISTS~\cite{ding2020iqa} measure the perceptual similarity between restored and reference videos, while CLIPIQA~\cite{Wang_Chan_Loy_2023}, NIQE~\cite{6353522}, and MUSIQ~\cite{Ke_2021_ICCV} assess no-reference image quality. We use DOVER~\cite{Wu_2023_ICCV} to evaluate overall perceptual video quality. Full-reference metrics are computed only on datasets with reference videos.

\noindent\textbf{Implementation Details.}
We use Wan2.2-5B~\cite{wan2025} as the backbone and fine-tune all DiT parameters. We fix the restoration timestep to $t=910$ during both training and inference. We use RIFE~\cite{huang2022rife} for frame interpolation. The Base variant uses the original Wan2.2 VAE, while the Tiny variant uses a publicly available lightweight autoencoder~\cite{BoerBohan2025TAEHV}. Before Stage~1, we fine-tune only the Tiny encoder on UltraVideo~\cite{NEURIPS2025_eeb3df2d} to match the latents of the frozen Wan2.2 encoder. In both variants, the encoder and decoder are frozen throughout all three Stream-STVSR training stages. We use LucidFlux~\cite{ICLR2026_8ac80f6c} as the image super-resolution teacher for IPD during training. During inference, we use the one-step diffusion model StrSR~\cite{wang2026strsr} to generate reference frames. Each chunk contains 5 latent frames, and the recent history KV cache stores entries for the 5 most recent latent frames.

We train on 8 GPUs with a global batch size of 8. The HR and LR training resolutions are $320\times640$ and $80\times160$, respectively. We generate low-resolution, low-frame-rate inputs for STVSR training by applying the Real-ESRGAN~\cite{Wang_2021_ICCV} degradation pipeline followed by temporal subsampling. All stages use AdamW with a weight decay of $10^{-4}$.
Stage~1 uses 57-frame clips from 2,053 HQ-VSR~\cite{chen2025dove} videos and the 500 highest-motion UltraVideo~\cite{NEURIPS2025_eeb3df2d} videos to improve restoration in high-motion scenes. See the supplementary material (Sec.~\ref{sec:additional_implementation}) for filtering details. We train for 20,000 steps at $2\times10^{-5}$. Stage~2 uses 800 DIV2K~\cite{Agustsson_2017_CVPR_Workshops} images and 2,052 HQ-VSR~\cite{chen2025dove} videos. We set the image ratio to 80\% and sample 2 frames per video clip. We fine-tune the DiT at $5\times10^{-6}$ with reconstruction, perceptual, and temporal consistency losses for 500 steps, without IPD or GAN losses. We then add these two losses for another 500 steps. Stage~3 uses 2,052 HQ-VSR~\cite{chen2025dove} videos to reconstruct 21 frames from 6 observed frames. We jointly fine-tune the DiT and interpolator for 500 steps at $5\times10^{-6}$ and $10^{-5}$, respectively. We use the same adversarial loss weight, $\lambda_{\mathrm{adv}}=10$, in Stages~2 and~3.

\subsection{Comparison with Existing Methods}
\label{sec:comparison_existing_methods}
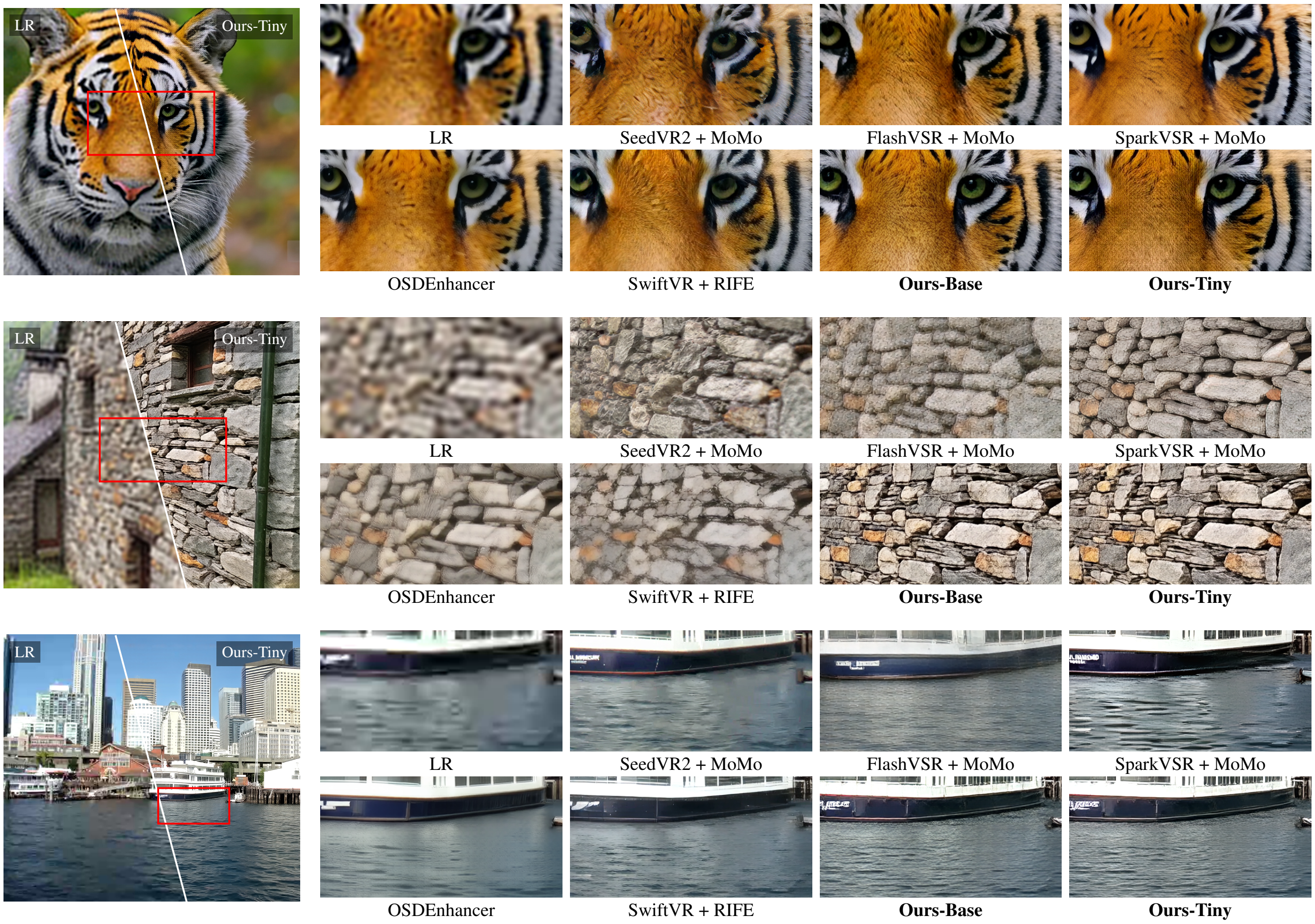
\begin{figure*}[t]
\centering
\begingroup
\newcommand{\qualcrop}[2]{%
  \begin{minipage}[t]{\qualcropwidth}\centering
  \fontsize{7}{8}\selectfont
  \setlength{\parskip}{0pt}
  \includegraphics[width=\linewidth]{\qualpath/#1}\par
  \nointerlineskip\vspace{1.5pt}#2\strut\par
  \end{minipage}%
}
\newcommand{\qualcontext}[6]{%
  \raisebox{3pt}{\begin{minipage}[c]{0.225\textwidth}\centering
  \begin{tikzpicture}[x=\linewidth,y=\dimexpr\linewidth*#2/#1\relax]
    \node[anchor=south west,inner sep=0] at (0,0)
      {\includegraphics[width=\linewidth]{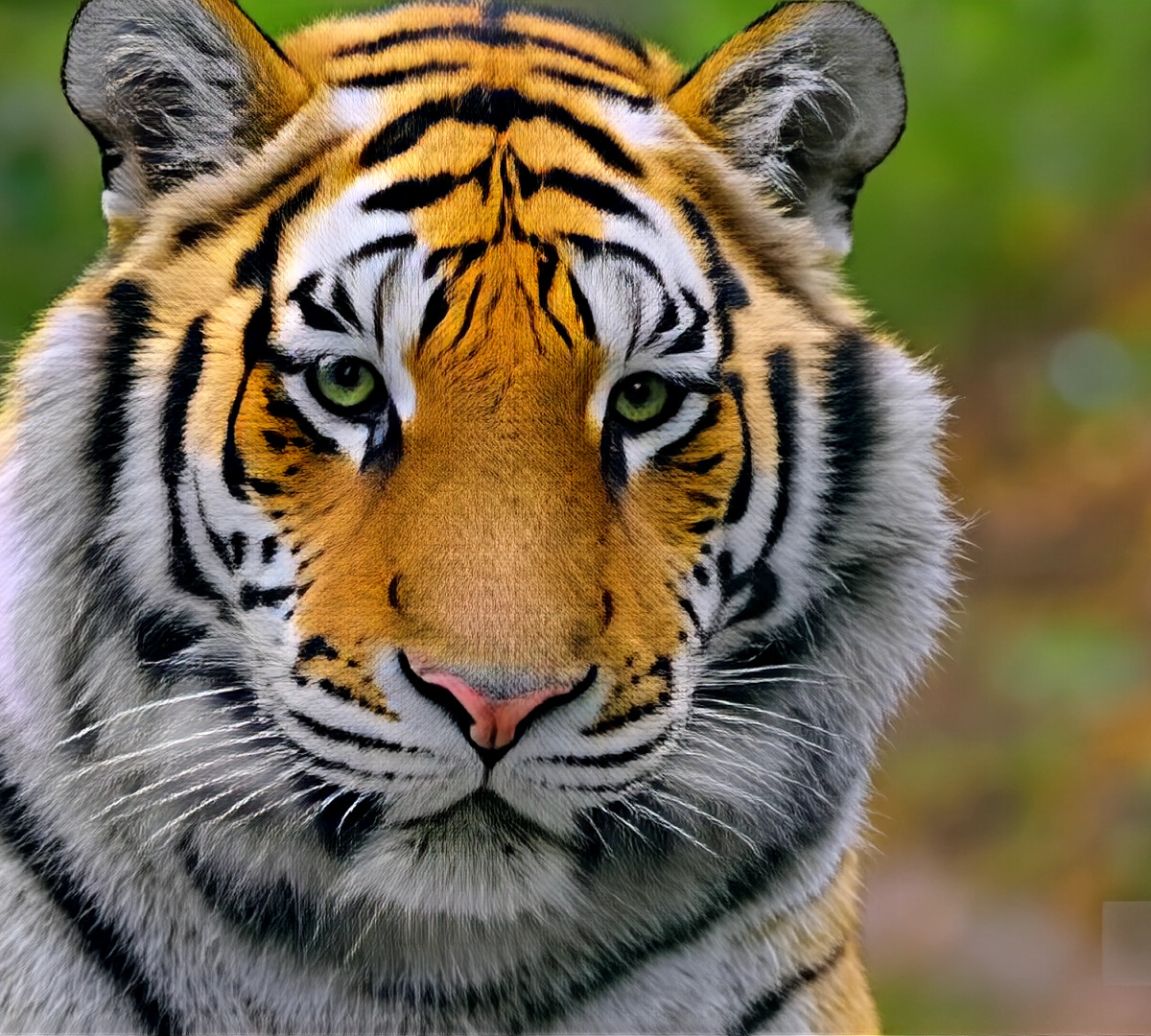}};
    \begin{scope}
      \clip (0,0)--(0.62,0)--(0.38,1)--(0,1)--cycle;
      \node[anchor=south west,inner sep=0] at (0,0)
        {\includegraphics[width=\linewidth]{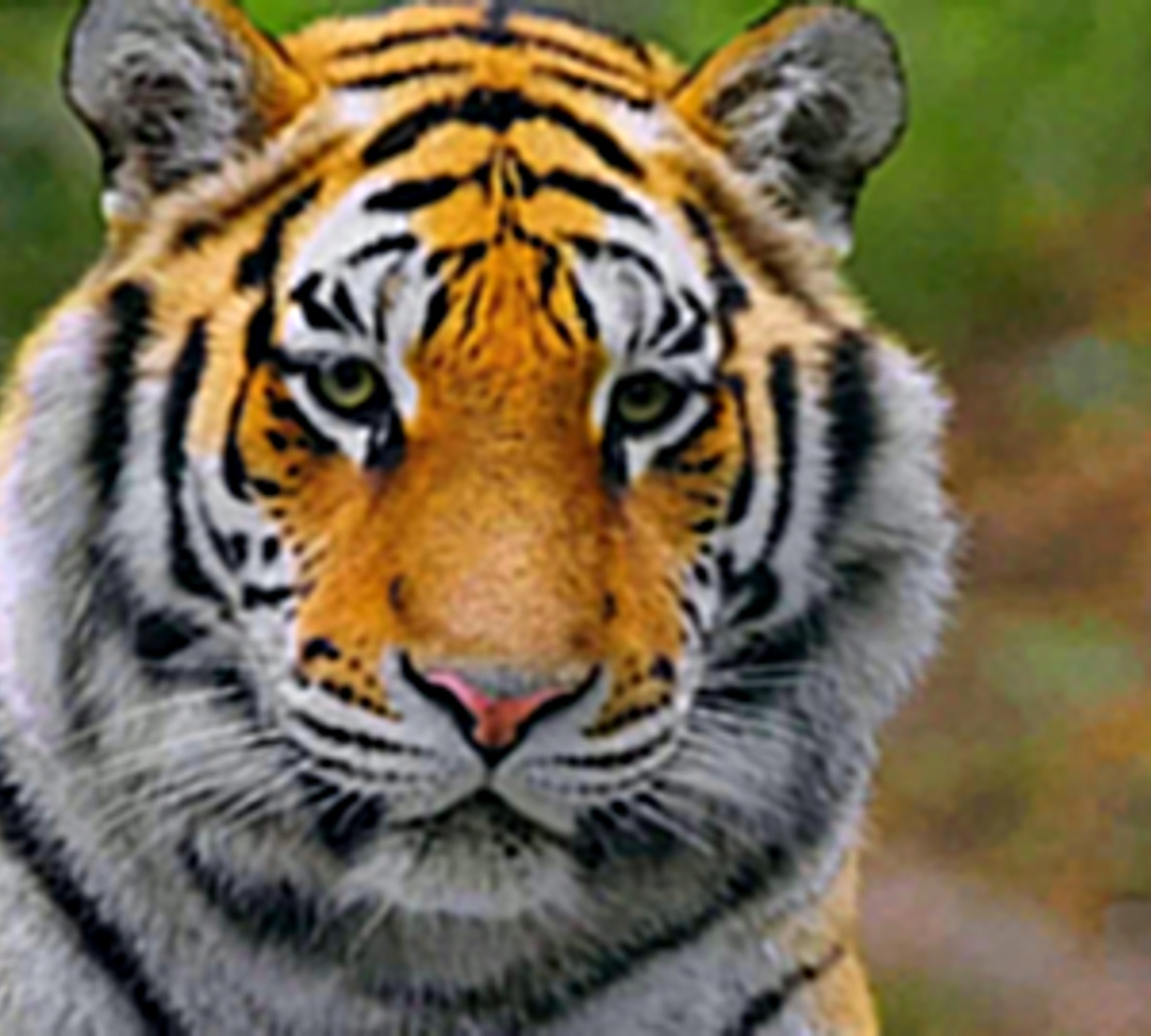}};
    \end{scope}
    \draw[white,line width=0.7pt] (0.38,1)--(0.62,0);
    \draw[red,line width=0.7pt]
      ({#3/#1},{1-(#4+#6)/#2}) rectangle ({(#3+#5)/#1},{1-#4/#2});
    \node[anchor=north west,inner sep=2pt,text=white,fill=black,fill opacity=0.45,text opacity=1,font=\fontsize{6}{7}\selectfont] at (0.02,0.98) {LR};
    \node[anchor=north east,inner sep=2pt,text=white,fill=black,fill opacity=0.45,text opacity=1,font=\fontsize{6}{7}\selectfont] at (0.98,0.98) {Ours-Tiny};
  \end{tikzpicture}\par
  \end{minipage}}%
}
\newcommand{\qualgrid}[2]{%
  \hfill\begin{minipage}[c]{0.765\textwidth}\centering
  \setlength{\qualcropwidth}{0.24\linewidth}
  \begin{tabular}{@{}c@{\hspace{3pt}}c@{\hspace{3pt}}c@{\hspace{3pt}}c@{}}
    \qualcrop{#1}{#2} &
    \qualcrop{crop-seedvr2-momo.png}{SeedVR2 + MoMo} &
    \qualcrop{crop-flashvsr-momo.png}{FlashVSR + MoMo} &
    \qualcrop{crop-sparkvsr-momo.png}{SparkVSR + MoMo} \\[0pt]
    \qualcrop{crop-osdenhancer.png}{OSDEnhancer} &
    \qualcrop{crop-swiftvr-rife.png}{SwiftVR + RIFE} &
    \qualcrop{crop-ours-base.png}{\textbf{Ours-Base}} &
    \qualcrop{crop-ours-tiny.png}{\textbf{Ours-Tiny}}
  \end{tabular}
  \end{minipage}\par
}
\def\qualpath{figures/fig04-qualitative/sample-a}
\noindent\qualcontext{1200}{1080}{344}{336}{512}{256}%
\qualgrid{crop-lr.png}{LR}
\vspace{7pt}
\def\qualpath{figures/fig04-qualitative/sample-b}
\noindent\qualcontext{1200}{1080}{392}{390}{512}{256}%
\qualgrid{crop-lr.png}{LR}
\vspace{7pt}
\def\qualpath{figures/fig04-qualitative/sample-c}
\noindent\qualcontext{2134}{1920}{1118}{1101}{512}{256}%
\qualgrid{crop-lr.png}{LR}
\endgroup
\caption{Qualitative comparison with representative VSR methods.}
\label{fig:qualitative_comparison}
\end{figure*}

We compare Stream-STVSR with two space-time restoration methods, VEnhancer~\cite{he2024venhancer} and OSDEnhancer~\cite{wei2026osdenhancer}. We also evaluate six combinations by pairing each of the video super-resolution models SeedVR2~\cite{wang2025seedvr2}, FlashVSR~\cite{Zhuang_2026_CVPR}, and SparkVSR~\cite{yu2026sparkvsrinteractivevideosuperresolution} with both frame interpolators, MoMo~\cite{Lew_Choi_Shin_Jung_Yoon_2025} and SPEED~\cite{zhang2026speed}. For the real-time comparison, we pair SwiftVR~\cite{yan2026swiftvr} with RIFE~\cite{huang2022rife}.

\noindent\textbf{Quantitative Comparisons.}
Table~\ref{tab:main_comparison} summarizes the quantitative comparison on four datasets. Stream-STVSR achieves competitive perceptual quality against non-real-time methods and performs better on most perceptual metrics within the real-time group. For example, compared with SwiftVR+RIFE on YouHQ40, Stream-STVSR improves MUSIQ by approximately 12.6\% and reduces NIQE by approximately 8.2\%.

Stream-STVSR processes 721 input frames in 25.07 seconds, averaging 28.75 input frames per second. At this rate, Stream-STVSR processes 24 FPS input in real time and produces 1080p output at 48 FPS. The measured input throughput is $3.7\times$ that of FlashVSR+SPEED and $40.3\times$ that of OSDEnhancer.

\noindent\textbf{Qualitative Comparisons.}
Figure~\ref{fig:qualitative_comparison} presents visual comparisons on YouHQ40 and VideoLQ, with enlarged local regions to highlight differences in texture and structure. \mbox{Stream-STVSR} recovers clear textures and structures while operating in real time. For example, in the second case, some competing methods oversmooth the stone wall or produce blurred stone boundaries, whereas \mbox{Stream-STVSR} restores more clearly defined stone contours, gaps between stones, and surface textures. In the other examples, our method also recovers fine fur around the tiger's eyes and detailed ripples on the water surface. These qualitative observations are consistent with the perceptual quality comparisons in Table~\ref{tab:main_comparison}.

\subsection{Ablation Study}
\label{sec:ablation_study}

\begin{table}[t]
\centering
\caption{Ablation of training strategies on UDM10~\cite{PFNL}.}
\label{tab:training_stages}
\small
\begin{tabular}{lccc}
\toprule
Metric & Stage~1 & Stage~2 & Stage~3 \\
\midrule
CLIPIQA $\uparrow$ & 0.5061 & 0.5690 & \textbf{0.5882} \\
NIQE $\downarrow$  & 4.388  & 3.653 & \textbf{3.557} \\
MUSIQ $\uparrow$   & 63.45  & 65.55 & \textbf{65.61} \\
DOVER $\uparrow$   & 0.6490 & 0.6394 & \textbf{0.6590} \\
\bottomrule
\end{tabular}
\end{table}

\noindent\textbf{Training Strategy.}
As shown in Table~\ref{tab:training_stages}, pixel-space fine-tuning in Stage~2 improves all three frame-level metrics over latent reconstruction in Stage~1. Joint fine-tuning of the restoration model and interpolator in Stage~3 yields the best scores on all four metrics.

\begin{table}[t]
\centering
\caption{Ablation of IPD and RRM on UDM10~\cite{PFNL}.}
\label{tab:spatial_priors}
\small
\begin{tabular}{lccc}
\toprule
Metric & Full model & w/o IPD & w/o RRM \\
\midrule
CLIPIQA $\uparrow$ & \textbf{0.5882} & 0.5424 & 0.4417 \\
NIQE $\downarrow$  & \textbf{3.557} & 3.811 & 4.612 \\
MUSIQ $\uparrow$   & \textbf{65.61} & 62.52 & 51.99 \\
DOVER $\uparrow$   & \textbf{0.6590} & 0.6246 & 0.4722 \\
\bottomrule
\end{tabular}
\end{table}

\noindent\textbf{Image priors.}
As shown in Table~\ref{tab:spatial_priors}, removing either IPD or RRM degrades all four perceptual metrics on UDM10. For example, the DOVER score drops from 0.6590 for the full model to 0.6246 without IPD and 0.4722 without RRM. These results suggest that both distilling spatial priors from an image super-resolution teacher during training and reusing enhanced reference frames across video chunks during restoration improve perceptual quality.

\section{Conclusion}
\label{sec:conclusion}

We present Stream-STVSR, a one-step diffusion-based framework for real-time streaming STVSR. To the best of our knowledge, Stream-STVSR is the first diffusion-based framework for real-time streaming STVSR. Stream-STVSR uses block-causal modeling to process incoming video chunk by chunk, increasing both spatial resolution and frame rate. Through rolling reference memory and image prior distillation, we use image super-resolution priors to improve detail recovery and perceptual quality. Experiments show that Stream-STVSR achieves competitive restoration quality with real-time processing, offering a practical solution for streaming STVSR.

\section*{Ethics Statement}
We used all models, datasets, and other resources solely for the non-commercial research reported in this paper.

{\small
\bibliographystyle{ieeenat_fullname}
\bibliography{main}
}

\clearpage
\maketitlesupplementary
\appendix

\section{Additional Implementation Details}
\label{sec:additional_implementation}
We fine-tune the Tiny VAE encoder for 8,000 steps on 61-frame crops from UltraVideo~\cite{NEURIPS2025_eeb3df2d} at a spatial resolution of $384\times384$ pixels.
To construct the high-motion subset for Stage~1, we rank all 42,184 UltraVideo-Short videos by the dataset's motion\_score in descending order and select the top 500 for training.
For Stage~3 IPD, we condition the teacher on the frame at the sampled output timestamp from the degraded sequence before temporal subsampling.

\section{Additional Ablation Study}
\label{sec:additional_ablation}

\noindent\textbf{Latest Reference Retention.}
We use MovieLQ~\cite{pmlr-v306-zhang26dm} because its 1,000-frame clips extend well beyond the recent history window. This lets us test whether keeping a reference available after it leaves the window improves restoration quality.
Both variants use selected codec I-frames as references. An image super-resolution model enhances each selected frame, and the lightweight encoder encodes it once. The baseline uses a reference only while its frame is in the recent history window. With RRM, subsequent chunks can still use the latest reference latent after its frame leaves the window, until a new reference latent is ready. As shown in Table~\ref{tab:movielq_reference}, RRM performs better on all four no-reference metrics over the full video. RRM lets later chunks use details from the latest enhanced reference frame even after it leaves the history window, which helps explain these gains.

\begin{table}[!ht]
\centering
\caption{Ablation of latest reference retention on MovieLQ~\cite{pmlr-v306-zhang26dm}.}
\label{tab:movielq_reference}
\small
\begin{tabular}{lcc}
\toprule
Metric & RRM & Baseline \\
\midrule
CLIPIQA $\uparrow$ & \textbf{0.5375} & 0.4635 \\
NIQE $\downarrow$  & \textbf{2.976}  & 3.138  \\
MUSIQ $\uparrow$   & \textbf{66.43}  & 63.24  \\
DOVER $\uparrow$   & \textbf{0.6117} & 0.5822 \\
\bottomrule
\end{tabular}
\end{table}

\section{Online Streaming Efficiency Evaluation}
\label{sec:online_streaming_efficiency}
We evaluate Stream-STVSR under simulated real-time frame arrivals to further demonstrate its advantages in real-world applications. After warm-up on 2 GPUs, we release 270p frames at 24~FPS for $4\times$ super-resolution and $2\times$ interpolation to 1080p at 48~FPS. First-frame latency spans the release of the first input frame to receipt of the first output by the video writer. For each non-interpolated frame, timing starts when its input becomes available and ends when the writer receives the result. For interpolated frames, timing starts midway between the two input arrivals.

\begin{table}[!ht]
\centering
\caption{Online streaming latency (ms) on 2 GPUs. Ours-Tiny and Ours-Tiny$^{\dagger}$ use chunk sizes of 5 and 1, respectively.}
\label{tab:streaming_latency}
\small
\begin{tabular}{@{}lccc@{}}
\toprule
 & & \multicolumn{2}{c}{Per-frame latency} \\
\cmidrule(l){3-4}
\multicolumn{1}{@{}c}{\raisebox{7.88bp}[0pt][0pt]{Method}} &
\raisebox{7.88bp}[0pt][0pt]{First frame} & P50 & P95 \\
\midrule
FlashVSR + SPEED & 3,107 & 36,441 & 68,224 \\
SwiftVR + RIFE & 1,448 & 534 & 970 \\
Ours-Tiny & 1,407 & 1,183 & 1,637 \\
Ours-Tiny$^{\dagger}$ & \textbf{788} & \textbf{418} & \textbf{846} \\
\bottomrule
\end{tabular}
\end{table}

As shown in Table~\ref{tab:streaming_latency}, Stream-STVSR with a chunk size of 1 has the lowest latency on all three measures. It delivers the first frame in 788~ms, compared with 1,448~ms for SwiftVR + RIFE. This advantage persists beyond startup: median and 95th-percentile latencies fall from 534 and 970~ms with SwiftVR + RIFE to 418 and 846~ms with Stream-STVSR.

Reducing the chunk size from 5 to 1 lowers median latency from 1,183 to 418~ms. As shown in Table~\ref{tab:chunk_quality}, both chunk sizes achieve similar restoration quality on UDM10. We therefore recommend a chunk size of 1 for latency-sensitive applications.

\begin{table}[!ht]
\centering
\caption{Restoration quality by chunk size on UDM10~\cite{PFNL}. Ours-Tiny and Ours-Tiny$^{\dagger}$ use chunk sizes of 5 and 1, respectively.}
\label{tab:chunk_quality}
\small
\begin{tabular}{lcc}
\toprule
Metric & Ours-Tiny & Ours-Tiny$^{\dagger}$ \\
\midrule
PSNR $\uparrow$    & 22.74 & \textbf{22.84} \\
SSIM $\uparrow$    & \textbf{0.6671} & 0.6536 \\
LPIPS $\downarrow$ & \textbf{0.3318} & 0.3573 \\
DISTS $\downarrow$ & \textbf{0.1850} & 0.2089 \\
MUSIQ $\uparrow$   & \textbf{65.61} & 65.49 \\
NIQE $\downarrow$  & \textbf{3.557} & 3.576 \\
CLIPIQA $\uparrow$ & 0.5882 & \textbf{0.5991} \\
DOVER $\uparrow$   & \textbf{0.6590} & 0.6444 \\
\bottomrule
\end{tabular}
\end{table}

\section{Additional Qualitative Results}
\label{sec:additional_qualitative}
Figures~\ref{fig:extra-qualitative} and~\ref{fig:extra-qualitative-real} show additional qualitative comparisons using the same settings as in Sec.~\ref{sec:comparison_existing_methods}.

\begingroup
\newcommand{\qualcrop}[2]{%
  \begin{minipage}[t]{\qualcropwidth}\centering
  \fontsize{7}{8}\selectfont
  \setlength{\parskip}{0pt}
  \includegraphics[width=\linewidth]{\qualpath/#1}\par
  \nointerlineskip\vspace{1.5pt}#2\strut\par
  \end{minipage}%
}
\newcommand{\qualcontext}[4]{%
  \raisebox{3pt}{\begin{minipage}[c]{0.225\textwidth}\centering
  \begin{tikzpicture}[x=\linewidth,y=\dimexpr\linewidth*#2/#1\relax]
    \node[anchor=south west,inner sep=0] at (0,0)
      {\includegraphics[width=\linewidth]{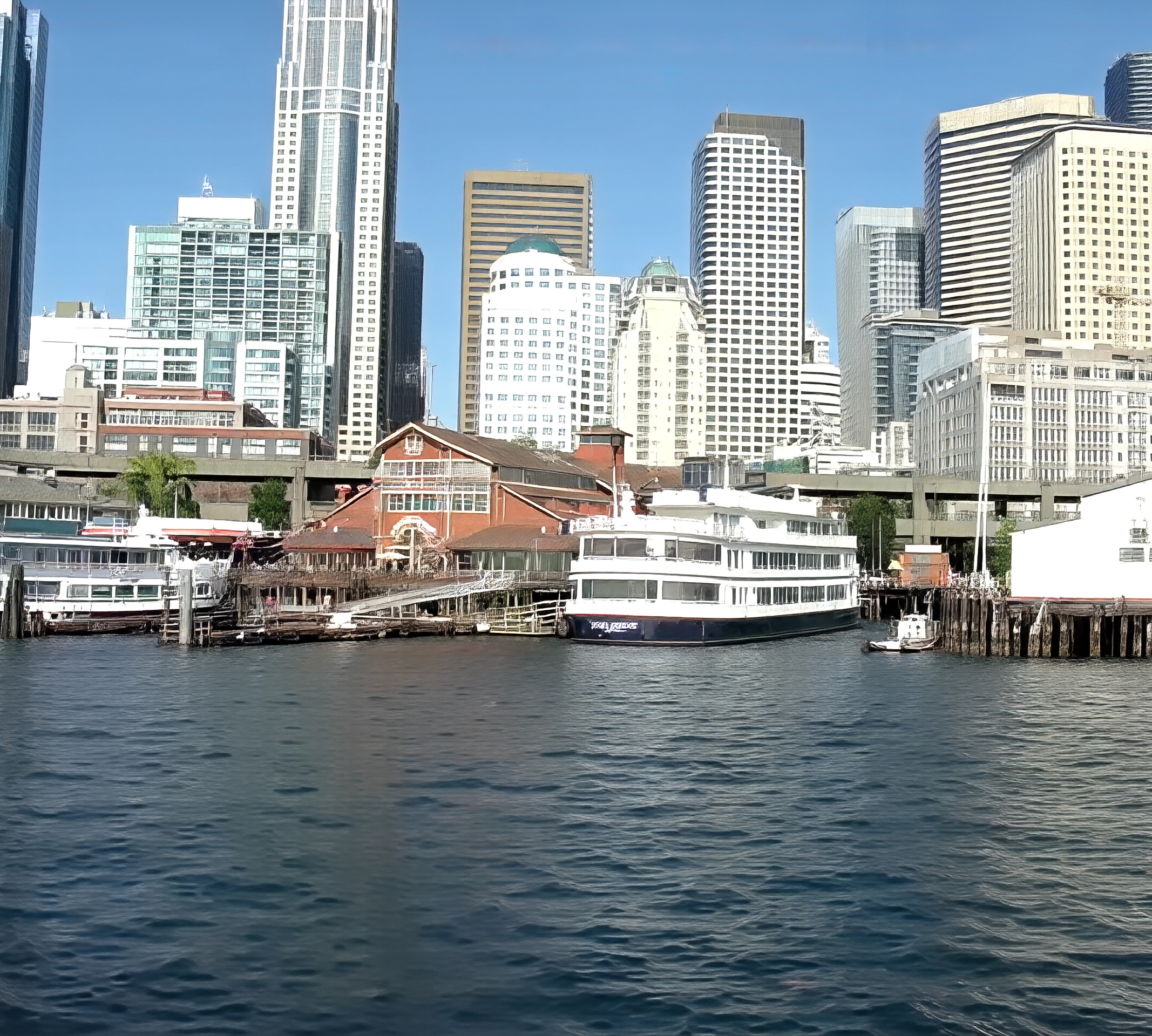}};
    \begin{scope}
      \clip (0,0)--(0.62,0)--(0.38,1)--(0,1)--cycle;
      \node[anchor=south west,inner sep=0] at (0,0)
        {\includegraphics[width=\linewidth]{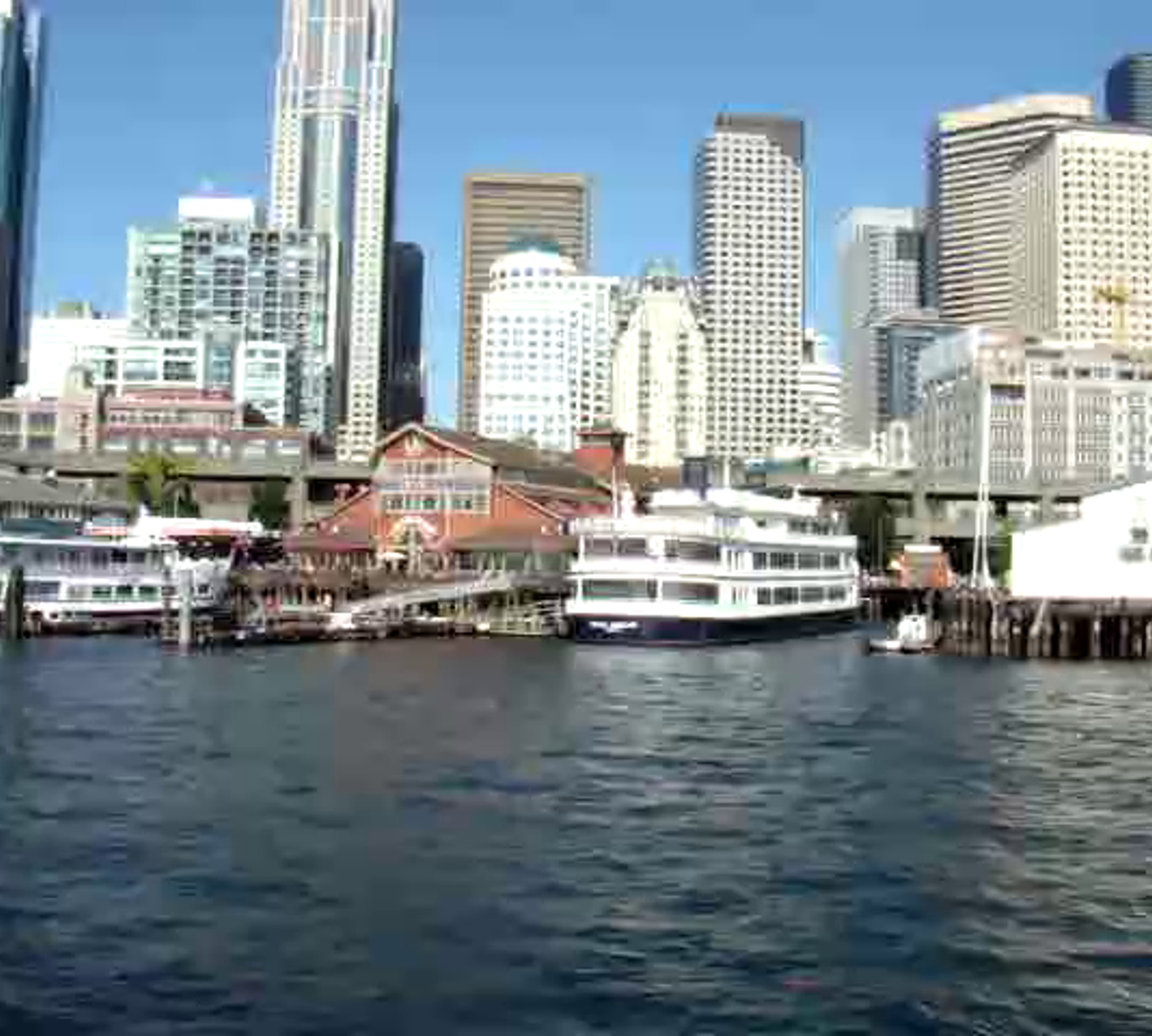}};
    \end{scope}
    \draw[white,line width=0.7pt] (0.38,1)--(0.62,0);
    \draw[red,line width=0.7pt]
      ({#3/#1},{1-(#4+256)/#2}) rectangle ({(#3+512)/#1},{1-#4/#2});
    \node[anchor=north west,inner sep=2pt,text=white,fill=black,fill opacity=0.45,text opacity=1,font=\fontsize{6}{7}\selectfont] at (0.02,0.98) {LR};
    \node[anchor=north east,inner sep=2pt,text=white,fill=black,fill opacity=0.45,text opacity=1,font=\fontsize{6}{7}\selectfont] at (0.98,0.98) {Ours-Tiny};
    \pgfresetboundingbox
    \path[use as bounding box] (0,0) rectangle (1,1);
  \end{tikzpicture}\par
  \end{minipage}}%
}
\newcommand{\qualgrid}[2]{%
  \hfill\begin{minipage}[c]{0.765\textwidth}\centering
  \setlength{\qualcropwidth}{0.24\linewidth}
  \begin{tabular}{@{}c@{\hspace{3pt}}c@{\hspace{3pt}}c@{\hspace{3pt}}c@{}}
    \qualcrop{#1}{#2} &
    \qualcrop{crop-seedvr2-momo.png}{SeedVR2 + MoMo} &
    \qualcrop{crop-flashvsr-momo.png}{FlashVSR + MoMo} &
    \qualcrop{crop-sparkvsr-momo.png}{SparkVSR + MoMo} \\[0pt]
    \qualcrop{crop-osdenhancer.png}{OSDEnhancer} &
    \qualcrop{crop-swiftvr-rife.png}{SwiftVR + RIFE} &
    \qualcrop{crop-ours-base.png}{\textbf{Ours-Base}} &
    \qualcrop{crop-ours-tiny.png}{\textbf{Ours-Tiny}}
  \end{tabular}
  \end{minipage}\par
}
\newcommand{\qualexample}[5]{%
  \def\qualpath{figures/#1}%
  \noindent\qualcontext{#2}{#3}{#4}{#5}%
  \qualgrid{crop-lr.png}{LR}%
  \vspace{\qualrowsep}%
}
\setlength{\qualrowsep}{2pt}
\begin{figure*}[p]
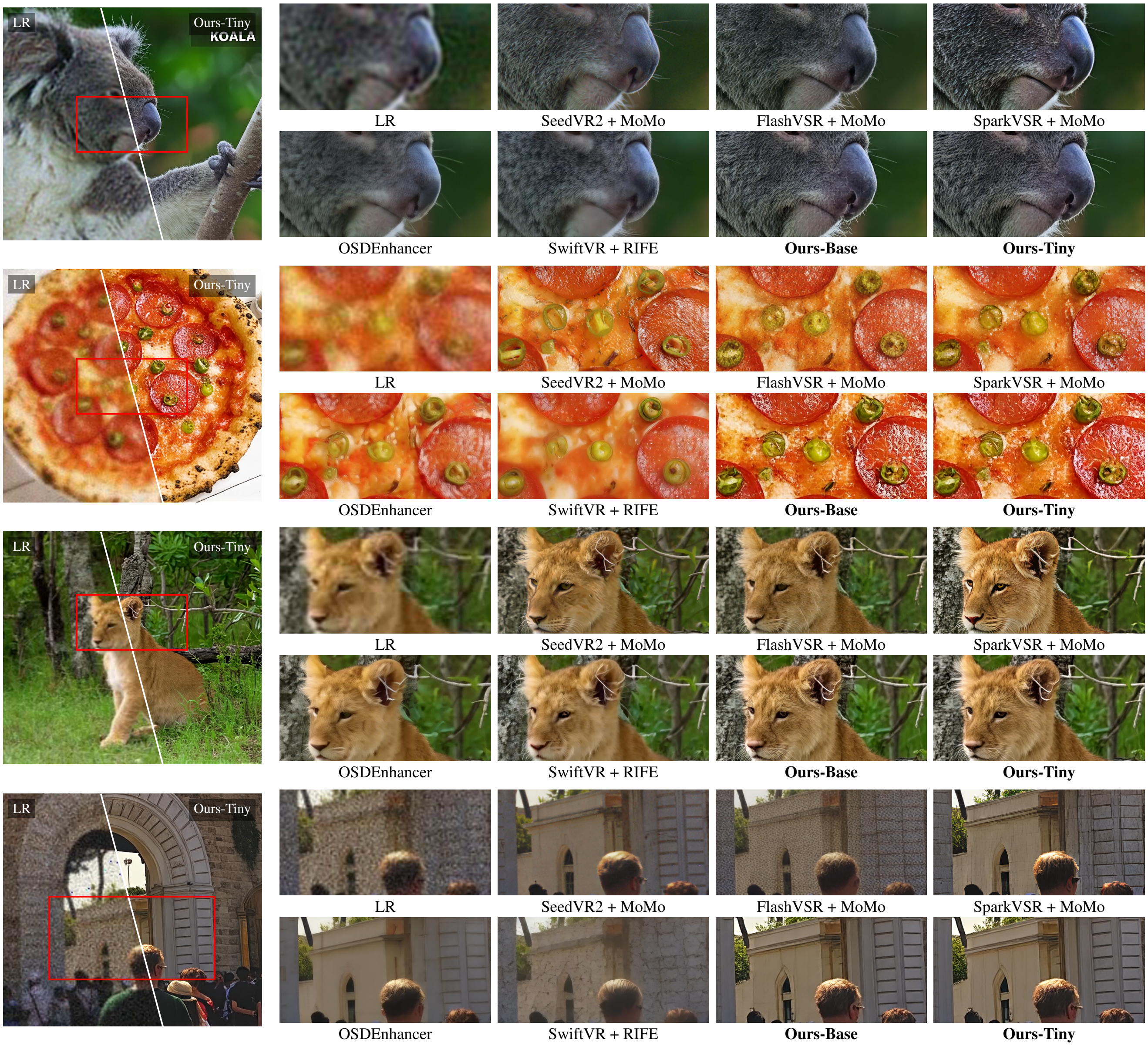

\centering
\qualexample{fig05-qualitative/sample-a}{1200}{1080}{344}{412}
\qualexample{fig05-qualitative/sample-b}{1200}{1080}{344}{412}
\qualexample{fig05-qualitative/sample-c}{1200}{1080}{344}{292}
\qualexample{fig05-qualitative/sample-d}{800}{720}{144}{318}
\caption{Additional qualitative comparisons on YouHQ40 and UDM10. The red box marks the region shown for each method.}
\label{fig:extra-qualitative}
\end{figure*}

\setlength{\qualrowsep}{7pt}
\begin{figure*}[p]
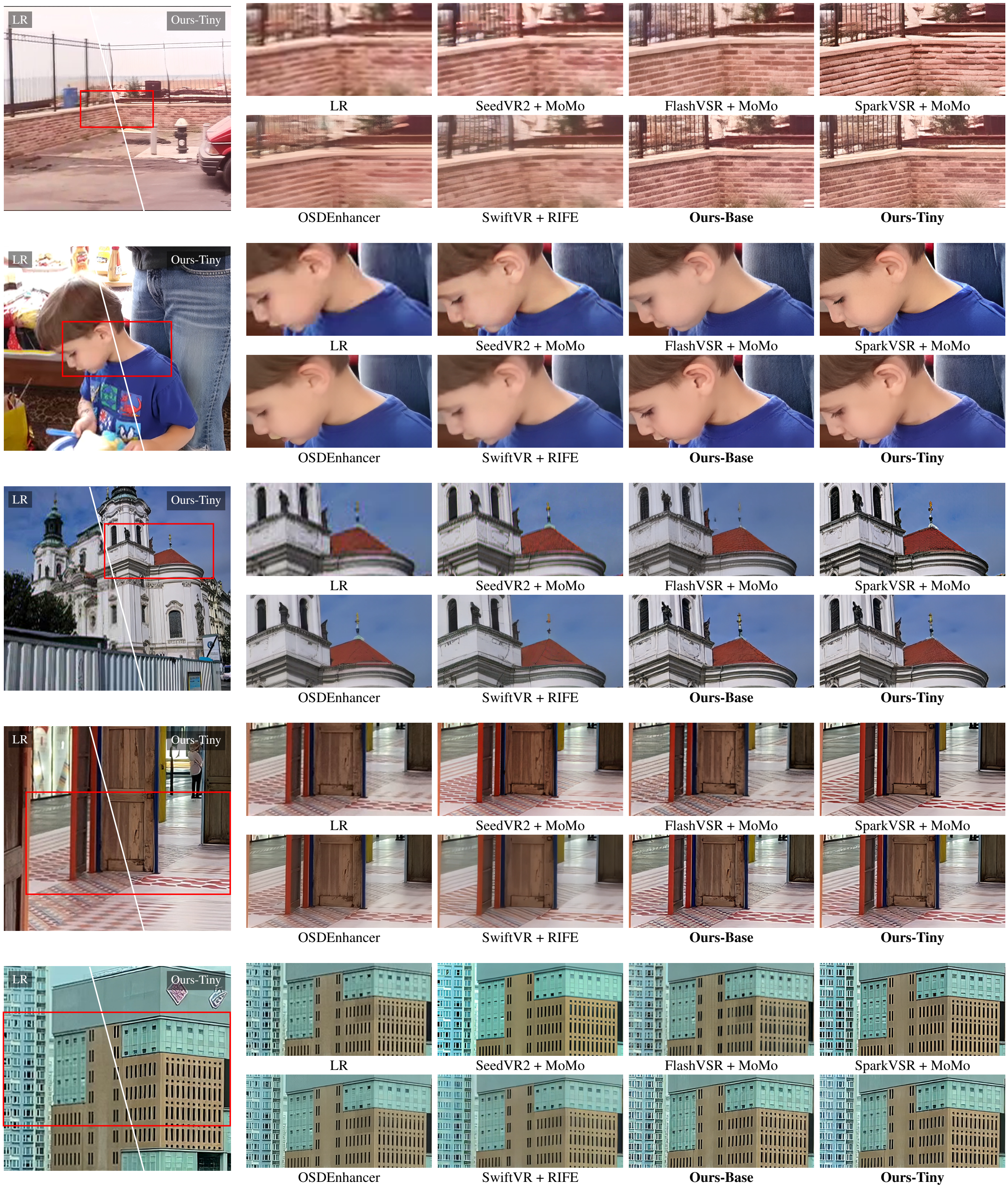

\centering
\qualexample{fig06-qualitative/sample-a}{1600}{1440}{544}{592}
\qualexample{fig06-qualitative/sample-b}{1067}{960}{278}{352}
\qualexample{fig06-qualitative/sample-c}{1067}{960}{476}{174}
\qualexample{fig06-qualitative/sample-d}{569}{512}{57}{164}
\qualexample{fig06-qualitative/sample-e}{512}{461}{0}{103}
\caption{Additional qualitative comparisons on VideoLQ and RealVSR.}
\label{fig:extra-qualitative-real}
\end{figure*}
\endgroup

\end{document}